\documentclass[11pt]{article}
\PassOptionsToPackage{table}{xcolor}
\usepackage[preprint]{acl}

\usepackage[labelfont=bf]{caption}
\usepackage{subcaption}
\usepackage{natbib}
\usepackage{times}
\usepackage{latexsym}
\usepackage[T1]{fontenc}
\usepackage[utf8]{inputenc}
\usepackage{microtype}
\usepackage{amsmath,amssymb,amsfonts}
\usepackage{graphicx}
\usepackage{booktabs}
\usepackage{multirow}

\usepackage[table]{xcolor}
\usepackage{placeins}
\usepackage[raggedright]{titlesec}
\hypersetup{colorlinks=true, allcolors=blue!60!black}
\usepackage{bm}
\usepackage{tikz}
\usetikzlibrary{positioning, arrows.meta}


\definecolor{hc}{RGB}{0, 114, 178}    
\definecolor{dc}{RGB}{213, 94, 0}     

\DeclareMathOperator{\softmax}{softmax}

\tikzset{
  box/.style={
    draw=black,
    rounded corners=3pt,
    align=center,
    inner sep=5pt,
    minimum height=8mm,
    fill=white
  },
  new/.style={
    draw=dc,
    text=dc
  },
  arr/.style={
    -{Stealth[length=2mm]},
    thick
  }
}

\title{\textbf{LARVAE: Lightweight Aligned Residual Variational Autoencoders}}

\author{
  Levon Papikyan\textsuperscript{*}, Elliot Lichtman\textsuperscript{*}, Awni Altabaa, John Lafferty \\[3pt]
  Yale University \\[3pt]
}

\date{}

\begin{document}
\maketitle

\begingroup
\renewcommand\thefootnote{*}
\footnotetext{These authors contributed equally to this paper.}
\endgroup

\begin{abstract}
The hidden states of large language models (LLMs) encode rich semantic and stylistic attributes, yet these factors are deeply entangled within a single activation space. 
We introduce a simple and effective framework for isolating and controlling interpretable attributes of documents such as topic and language by adapting a frozen, 
pretrained LLM. Our approach builds a variational autoencoder (VAE) using lightweight LoRA adapters attached to a frozen Qwen2.5 backbone, which serves as an encoder 
and a prefix-conditioned decoder. To disentangle specific attributes, we align the latents to external reference distributions. However, instead of using the full 
adapted hidden state $h_{\text{LoRA}}$, we align the residual $\Delta h = h_{\text{LoRA}} - h_{\text{base}}$ of the adapted model relative to the frozen base model. 
As a case study, we show how the proposed LARVAE architecture separates topical information from language information when trained on English documents, 
enabling zero-shot cross-lingual topic transfer when presented with four unseen languages. The aligned latent also drives the English-only decoder to write 
on-topic text in four languages it was never trained on, prompted only by a short cue in the target language.
\end{abstract}

\section{Introduction}

Large language models encode a remarkable variety of information within their hidden states, from high-level semantic properties like topic to surface-level properties like language. Yet because these factors are superposed within a single activation space, extracting or controlling one attribute without inadvertently altering others remains difficult. If we want to read a document's topic regardless of the language, we need representations that are modular and disentangled.

Variational autoencoders (VAEs) offer a natural framework for exposing such latent structure in generative models. By pairing a pretrained language model with lightweight low-rank adapters (LoRA), we can train an encoder and a decoder that map text to a compact latent variable and reconstruct it back. In practice, however, training a text VAE runs into a fundamental identifiability problem: the standard variational objective neither forces the decoder to use the latent variable nor specifies what semantic meaning each latent dimension should capture \citep{bowman2016generating, locatello2019challenging}.

Even when we anchor the latent space using external supervision, a subtle leakage problem persists. Because the adapter modifies an already-expressive base model, the adapted final hidden state ($h_{\text{LoRA}}$) still contains the base model's original representation ($h_{\text{base}}$), which is heavily dominated by surface-level features like input language or correlated domain priors. As a result, a latent variable read from $h_{\text{LoRA}}$ entangles the target attribute with undesired information.

To combat this, we isolate what the adapter adds rather than reading the full hidden state. By computing the residual 
$$\Delta h = h_{\text{LoRA}} - h_{\text{base}}$$ 
of the latents before adaptation ($h_{\text{base}}$) and after adaptation ($h_{\text{LoRA}}$), we subtract away the base model's default representation and force the latent bottleneck to rely solely on the shift induced by supervision. Evaluated on \texttt{Qwen2.5-0.5B}, our contributions are as follows:
\begin{itemize}
    \item We introduce the \textbf{Lightweight Aligned Residual VAE (LARVAE)} architecture, which anchors variational posteriors to target reference distributions while reading from the activation difference $\Delta h = h_{\text{LoRA}} - h_{\text{base}}$ to isolate the chosen attribute and strip away base-model leakage.
    \item We show that anchoring $\Delta h$ to English LDA topics filters out linguistic identity, enabling zero-shot cross-lingual topic transfer across four unseen languages while cutting language predictability from the latent nearly in half.
    \item We show that the aligned latent steers the English-only decoder to write on-topic text in four unseen languages, prompted by a short cue in the target language and without retraining.
\end{itemize}

\section{Related Work}

\paragraph{Disentangled Representation Learning and Text VAEs.}
Variational autoencoders have long been studied for learning factorized text representations \citep{bowman2016generating}, including pretrained encoder-decoder VAEs such as Optimus \citep{li2020optimus}. Because purely unsupervised disentanglement is theoretically unidentifiable without supervision or inductive biases \citep{locatello2019challenging}, prior work incorporates auxiliary labels, multi-task objectives, or model surprisal to separate content from style \citep{hu2017toward,altabaa2024abstractors,altabaa2026surprisal}, alongside neural cross-lingual topic models \citep{bianchi2021cross}. However, adapting pretrained LLMs directly risks leaking base-model nuisance features such as surface language identity \citep{libovicky2020language} into the latent bottleneck.

\paragraph{Parameter-Efficient Adaptation and Residuals.}
Low-Rank Adaptation (LoRA) \citep{hu2022lora} freezes base weights and injects trainable low-rank updates, while Prefix-Tuning \citep{li2021prefix} steers frozen autoregressive decoders via continuous prefix embeddings. While prior work has composed capabilities via arithmetic over adapter weights and task vectors \citep{ilharco2023editing} or trained separate encoder backbones such as BERT for latent prefix control \citep{liu2024magic}, recent interpretability analysis shows that LoRA activation deltas ($h_{\text{adapted}} - h_{\text{base}}$) occupy a feature subspace geometrically distinct from base representations \citep{prasanth2026lora}. Building on this activation-delta perspective, we train supervised variational bottlenecks directly on adapter residuals $\Delta h$ from a single frozen LLM and map residuals into continuous prefix tokens.

\paragraph{Information Bottleneck Approaches.}
The information bottleneck (IB) principle~\citep{tishby1999information} has 
been made tractable for deep networks through a variational bound~\citep{alemi2017deep}, and the $\beta$-VAE objective has been given a similar IB interpretation in which limiting latent capacity encourages factorized representations~\citep{burgess2018understanding}.
Invariance to nuisance factors has been tied to minimal information about the input~\citep{achille2018emergence} and enforced directly by penalizing $I(z; c)$ for a specified factor $c$~\citep{moyer2018invariant}.
In NLP, the variational information bottleneck has been used to compress pretrained embeddings down to task-relevant information~\citep{li-eisner-2019-specializing} and to suppress irrelevant pretrained features during low-resource fine-tuning~\citep{mahabadi2021variational}.
Our objective can be read as a supervised form of the VIB with the alignment target $y$ as the relevance variable, but rather than relying only on the KL penalty to discard nuisance information such as surface language, the residual readout $\Delta h = h_{\text{LoRA}} - h_{\text{base}}$ removes the frozen base representation before it reaches the bottleneck.

\section{The LARVAE Architecture}
\label{sec:architecture}

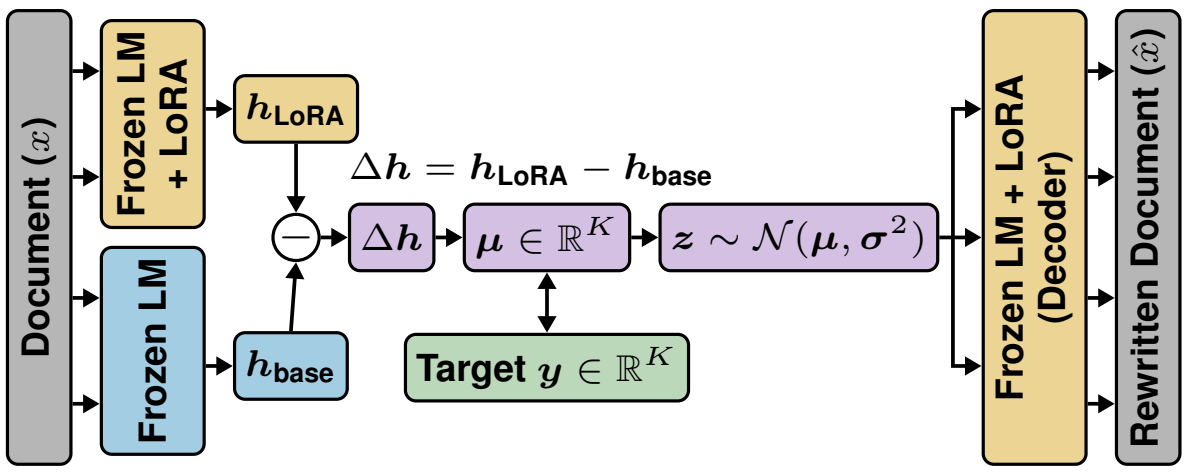
\begin{figure}[t!]
\centering
\tikzset{
    docgray/.style={fill={rgb,255:red,182;green,182;blue,182}},
    onorange/.style={fill={rgb,255:red,235;green,212;blue,148}},
    offblue/.style={fill={rgb,255:red,163;green,205;blue,226}},
    deltapurple/.style={fill={rgb,255:red,212;green,192;blue,226}},
    targetgreen/.style={fill={rgb,255:red,188;green,216;blue,186}},
    basebox/.style={
        draw=black,
        line width=0.6pt,
        rounded corners=2pt,
        align=center,
        text=black,
        inner sep=2pt,
        font=\fontsize{7}{8}\selectfont\sffamily\bfseries
    },
    vbar/.style={
        basebox,
        minimum height=0.42cm,
        rotate=90
    },
    sqbox/.style={
        basebox,
        minimum width=0.5cm,
        minimum height=0.44cm
    },
    widebox/.style={
        basebox,
        minimum height=0.44cm
    },
    opnode/.style={
        circle,
        draw=black,
        fill=white,
        line width=0.6pt,
        minimum size=0.3cm,
        inner sep=0pt,
        font=\fontsize{8}{8}\selectfont\sffamily\bfseries
    },
    thickarr/.style={
        -{Triangle[length=1.1mm, width=1.2mm]},
        line width=0.7pt,
        draw=black
    },
    bidirarr/.style={
        {Triangle[length=1.1mm, width=1.2mm]}-{Triangle[length=1.1mm, width=1.2mm]},
        line width=0.7pt,
        draw=black
    }
}

\begin{tikzpicture}

\node[vbar, docgray, minimum width=3.0cm] (doc) at (0, 0) {Document ($x$)};
\coordinate (lmx) at ([xshift=0.18cm]doc.south);
\node[vbar, onorange, minimum width=1.3cm, minimum height=0.68cm, anchor=north] (lm_on) at (lmx |- 0,0.75) {Frozen LM \\ + LoRA};
\node[vbar, offblue, minimum width=1.3cm, minimum height=0.68cm, anchor=north] (lm_off) at (lmx |- 0,-0.75) {Frozen LM};
\foreach \y in {1.1, 0.4, -0.4, -1.1} \draw[thickarr] (doc.south |- 0,\y) -- (lmx |- 0,\y);

\coordinate (hx) at ([xshift=0.18cm]lm_on.south);
\node[sqbox, onorange, minimum width=0.62cm, anchor=west] (hon) at (hx |- 0,0.85) {$\boldsymbol{h}_{\text{LoRA}}$};
\node[sqbox, offblue, minimum width=0.62cm, anchor=west] (hoff) at (hx |- 0,-0.85) {$\boldsymbol{h}_{\text{base}}$};
\draw[thickarr] (lm_on.south |- hon.west) -- (hon.west);
\draw[thickarr] (lm_off.south |- hoff.west) -- (hoff.west);

\node[opnode] (sub) at (hon.center |- doc.center) {$-$};
\draw[thickarr] (hon.south) -- (sub.north);
\draw[thickarr] (hoff.north) -- (sub.south);

\node[sqbox, deltapurple, right=0.18cm of sub] (deltah) {$\Delta\boldsymbol{h}$};
\node[widebox, deltapurple, right=0.18cm of deltah] (mu) {$\boldsymbol{\mu} \in \mathbb{R}^K$};
\node[widebox, deltapurple, right=0.18cm of mu] (znode) {$\boldsymbol{z} \sim \mathcal{N}(\boldsymbol{\mu}, \boldsymbol{\sigma}^2)$};
\draw[thickarr] (sub.east) -- (deltah.west);
\draw[thickarr] (deltah.east) -- (mu.west);
\draw[thickarr] (mu.east) -- (znode.west);
\node[anchor=south west, inner sep=0pt, font=\fontsize{7}{8}\selectfont\sffamily\bfseries] (dhlabel) at ([yshift=3pt]deltah.north west) {$\Delta\boldsymbol{h} = \boldsymbol{h}_{\text{LoRA}} - \boldsymbol{h}_{\text{base}}$};

\node[widebox, targetgreen, below=0.4cm of mu] (target) {Target $\boldsymbol{y} \in \mathbb{R}^K$};
\draw[bidirarr] (mu.south) -- (target.north);

\coordinate (fan) at ([xshift=0.09cm]znode.east);
\coordinate (decx) at ([xshift=0.28cm]znode.east);
\node[vbar, onorange, minimum width=3.0cm, minimum height=0.68cm, anchor=north] (dec) at (decx) {Frozen LM + LoRA \\ (Decoder)};
\coordinate (outx) at ([xshift=0.18cm]dec.south);
\node[vbar, docgray, minimum width=3.0cm, anchor=north] (outdoc) at (outx) {Rewritten Document ($\hat{x}$)};

\draw[line width=0.7pt, draw=black] (znode.east) -- (fan);
\draw[thickarr] (fan) |- (decx |- 0,0.85);
\draw[thickarr] (fan) -- (decx);
\draw[thickarr] (fan) |- (decx |- 0,-0.85);
\foreach \y in {1.1, 0.4, -0.4, -1.1} \draw[thickarr] (dec.south |- 0,\y) -- (outx |- 0,\y);

\end{tikzpicture}%
\par\vspace{3pt}
{\footnotesize \textrm{LARVAE architecture}}


\caption{\small Overview of our adapter-residual alignment framework. Dual encoder pathways extract the adapter residual $\Delta\boldsymbol{h} = \boldsymbol{h}_{\text{LoRA}} - \boldsymbol{h}_{\text{base}}$ into a compact latent bottleneck $\boldsymbol{z}$ anchored to target $\boldsymbol{y}$ before decoding.}
\label{fig:architecture}
\end{figure}

Let $f$ be a frozen pretrained causal language model and $x = (x_1, \dots, x_T)$ be an input document of length $T$ (Figure~\ref{fig:architecture}). We pass $x$ through $f$ twice: once with the base weights alone, and once with an encoder LoRA adapter enabled. We extract the final-layer hidden state at the last token position $T$:
\begin{equation}
    h_{\text{base}} = f(x)_{T}, \qquad h_{\text{LoRA}} = f_{\text{LoRA}}(x)_{T}.
\end{equation}
Representing this hidden state with a readout vector $r(x) \in \mathbb{R}^{d}$, a linear projection parameterizes the mean $\mu \in \mathbb{R}^{K}$ and log-variance $\log \sigma^2 \in \mathbb{R}^{K}$ of a $K$-dimensional diagonal approximate Gaussian posterior:
\begin{align}
    \mu &= W_{\mu} r(x) + b_{\mu}, \\
    \log \sigma^2 &= W_{\sigma} r(x) + b_{\sigma}, \\
    z &= \mu + \sigma \odot \epsilon, \qquad \epsilon \sim \mathcal{N}(0, I_K).
\end{align}
A second linear projection maps $z$ into a continuous prefix embedding $p = W_p z + b_p \in \mathbb{R}^{d}$. The same frozen backbone $f$, equipped with a separate decoder LoRA adapter, autoregressively reconstructs $x$ conditioned on the latent embedding $p$. Only the LoRA adapters and the linear projection layers are trained; the base LLM parameters remain completely frozen.

\subsection{Adapter Result vs.\ Adapter Residual}
We compare two choices for the readout vector $r(x)$ under identical architectures and loss functions:
\begin{itemize}
    \item \textbf{Adapter Result ($r = h_{\text{\rm LoRA}}$):} Reads from the full hidden state of the adapted model, retaining everything the pretrained backbone already encodes about $x$. 
    \item \textbf{Adapter Residual ($r = \Delta h = h_{\text{\rm LoRA}} - h_{\text{\rm base}}$):} Subtracts the frozen base representation on the exact same input, isolating only the activation shift introduced by the supervised adapter.
\end{itemize}

\subsection{Training Objective}
To resolve latent identifiability,
training documents are paired with a target distribution $y \in \Delta^{K-1}$ over $K$ classes (e.g., an LDA topic mixture; Figure~\ref{fig:architecture}, bottom). We align the posterior mean to $y$ via $\hat{y} = \softmax(\mu)$ and minimize:
\begin{align*}
    \mathcal{L} &= \tfrac{1}{\overline{T}}\Big(\mathcal{L}_{\text{rec}} + \beta\,\mathcal{L}_{\text{KL}}\Big) + \lambda\,\mathcal{L}_{\text{align}}, \\
    \mathcal{L}_{\text{rec}} &= -{\mathbb E}_{q_\phi} \log p_{\theta}(x \mid z), \\
    \mathcal{L}_{\text{KL}} &= D_{\text{KL}}\big(q_{\phi}(z \mid x)\,\|\,\mathcal{N}(0, I)\big), \\
    \mathcal{L}_{\text{align}} &= \textstyle -\sum_{k=1}^{K} y_k \log \hat{y}_k,
\end{align*}
where $\overline{T}$ is the mean sequence length in the batch, $\beta = 0.5$ weights the KL regularizer, and $\lambda = 1.0$ weights the cross-entropy alignment loss.

\section{Zero-Shot Cross-Lingual Topic Transfer}
\label{sec:exp1}

\subsection{Dataset and Protocol}
\label{sec:exp1-protocol}
We evaluate LARVAE on the 20~Newsgroups corpus \citep{lang1995newsweeder}, comprising 18,846 posts across 20 discussion categories. Both variants ($r = h_{\text{LoRA}}$ and $r = \Delta h$) are trained exclusively on the \emph{English} training split ($9{,}770$ documents after cleaning, of which $977$ are held out for validation; Appendix~\ref{app:implementation}), aligning the $K = 20$ latent bottleneck to document topic mixtures from an English Latent Dirichlet Allocation (LDA) model \citep{blei2003latent}.

All experiments use \texttt{Qwen2.5-0.5B} ($d = 896$) as the frozen backbone, with LoRA \citep{hu2022lora} adapters (rank $r = 16$, $\alpha = 32$) on all attention projections of every block. Models are trained with AdamW \citep{loshchilov2019decoupled}, batch size $16$, and a warmup-then-cosine schedule over $4$ epochs; the encoder reads up to $512$ tokens and the decoder rewrites the first $128$ (full details in Appendix~\ref{app:implementation}). All comparisons between $h_{\text{LoRA}}$ and $\Delta h$ share identical seeds, data splits, adapter capacities, and optimization schedules.

At test time, we evaluate zero-shot transfer across $1,000$ English test documents and their sentence-level machine translations into four unseen languages: German, French, Spanish, and Chinese (Appendix~\ref{app:implementation}). Because parallel translations share identical underlying semantics, an ideal topic bottleneck should remain invariant to language while preserving topic fidelity. We evaluate both latent representations on 5-fold linear probe predictability for language (chance $= 20\%$). We evaluate topic accuracy for each translated text by comparing the largest coordinate of the encoded $\mu$ with the top LDA topic from the original English text.

\begin{figure}[t!]
\centering
\begin{subfigure}[b]{0.80\columnwidth}
    \centering
    \includegraphics{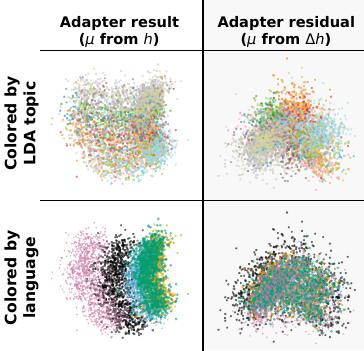}
    \caption{\footnotesize PCA of the latent mean $\boldsymbol{\mu}$ on 1,000 test documents across 5 languages.}
    \label{fig:tsne_single}
\end{subfigure}

\vspace{20pt}

\begin{subfigure}[b]{1\columnwidth}
    \centering
    \includegraphics{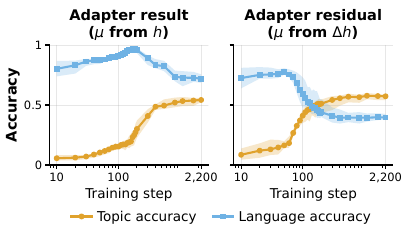}
    \caption{\footnotesize Mean language and topic predictability from $\mu$ assessed at all training checkpoints across all 5 languages, for 5 seeds. Crossing of the curves indicates disentanglement.}
    \label{fig:training}
\end{subfigure}

\caption{\small Cross-lingual topic invariance in the residual space ($\Delta h$). \textbf{(a)} Reading from $\Delta h$ mixes languages so translations of the same document cluster by topic. \textbf{(b)} With $\Delta h$, language predictability decreases sharply throughout training and dips below topic predictability.}
\label{fig:cross_lingual}
\end{figure}

\begin{figure}[t!]
\centering
\hskip-5pt\includegraphics{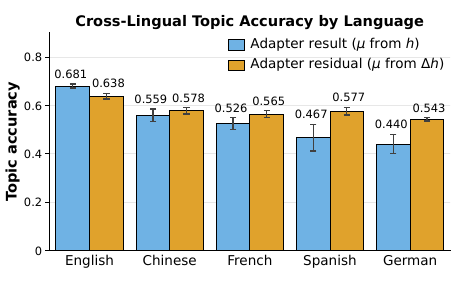}
\caption{\small Zero-shot cross-lingual Top-1 topic accuracy (5 seeds, 1,000 test documents): frequency with which the English original's top LDA topic is the top latent coordinate for translated text. Bars show the mean across seeds and error bars the standard deviation.}
\label{fig:topk}
\end{figure}

\subsection{Cross-Lingual Transfer}
\label{sec:single_attr}

When trained solely on English LDA targets, reading from the full adapter state $h_{\text{LoRA}}$ retains strong sensitivity to surface language: a linear probe predicts the document's language using $\softmax(\mu)$  generated from $h_{\text{LoRA}}$ with \textbf{72\%} accuracy (Figure~\ref{fig:training}). Subtracting the base activation via $\Delta h$ cuts language predictability nearly in half to \textbf{37\%} (approaching the 20\% uniform baseline), causing translations of the same document to overlap in latent space (Figure~\ref{fig:tsne_single}, right; see Appendix~\ref{app:cross_lingual}, Figure~\ref{fig:traj_combined} for training-step trajectories).

Crucially, removing linguistic leakage improves zero-shot cross-lingual topic transfer. As shown in Figure~\ref{fig:topk}, while $h_{\text{LoRA}}$ suffers a substantial drop on non-English inputs, $\mu$ read from $\Delta h$ yields much more consistent topic retrieval across English, German, French, Spanish, and Chinese despite only training on English documents (full per-language accuracies and seed variance are reported in Appendix~\ref{app:cross_lingual}, Table~\ref{tab:cross_lingual_details}).

\subsection{Cross-Lingual Generation from the Decoder}
\label{sec:exp1-generation}

The decoder LoRA is trained on English only, and conditioned on the latent alone it writes English. To control the
language, we append a short cue after the latent's prefix embedding in the desired generation language, \emph{``The text is about''}
(e.g.\ \emph{``Der Text handelt von''}), and let the decoder continue; the cue names no topic and no language, and nothing is
retrained. For each of the $K = 20$ LDA topics, we
average the sampled latents $z$ of the English test documents per topic group, and write 10 texts of
96 tokens from this mean in each language (200 texts per language). Each text is machine-translated back to English and
counted as correct when the topic it was written from is the English LDA's top topic (Top-1) or among its three most likely
topics (Top-3); we also report how many texts are written in the asked language.

\begin{table}[t]
\centering
\small
\setlength{\tabcolsep}{2.5pt}
\resizebox{\columnwidth}{!}{%
\begin{tabular}{lcccccc}
\toprule
 & \multicolumn{2}{c}{Top-1} & \multicolumn{2}{c}{Top-3} & \multicolumn{2}{c}{In language} \\
\cmidrule(lr){2-3}\cmidrule(lr){4-5}\cmidrule(lr){6-7}
Language & $h$ & $\Delta h$ & $h$ & $\Delta h$ & $h$ & $\Delta h$ \\
\midrule
English & $0.30 \pm 0.12$ & $0.39 \pm 0.10$ & $0.51 \pm 0.18$ & $0.61 \pm 0.13$ & $0.996$ & $0.997$ \\
German  & $0.17 \pm 0.07$ & $0.21 \pm 0.07$ & $0.35 \pm 0.10$ & $0.40 \pm 0.07$ & $0.935$ & $0.943$ \\
French  & $0.19 \pm 0.08$ & $0.25 \pm 0.04$ & $0.37 \pm 0.13$ & $0.46 \pm 0.07$ & $0.978$ & $0.973$ \\
Spanish & $0.22 \pm 0.11$ & $0.31 \pm 0.07$ & $0.44 \pm 0.15$ & $0.54 \pm 0.08$ & $0.985$ & $0.988$ \\
Chinese & $0.30 \pm 0.12$ & $0.35 \pm 0.07$ & $0.49 \pm 0.16$ & $0.57 \pm 0.08$ & $0.890$ & $0.929$ \\
\bottomrule
\end{tabular}%
}
\caption{\small Cross-lingual generation from the English-only models (share of the 200 texts per language; mean $\pm$ std across 5 seeds; chance 0.05 for Top-1 and 0.15 for Top-3). Top-1, Top-3: texts whose topic is the English LDA's top topic, or among its top three, after translation to English. In language: texts written in the cued language (mean).}
\label{tab:multilingual_generation}
\end{table}

Both read-outs consistently write in the prompted language. Crucially, despite the model only being aligned in English, topic recovery rates remain significantly above chance (5\% and 15\% for Top-1 and Top-3 respectively) across all languages. The numbers shown are also limited by the consistency of the LDA judge, which classifies the original English documents correctly $81.5$\% of the time. Despite variance across seeds, the adapter residual model on average outperforms the adapter result model in each category as shown in Table ~\ref{tab:multilingual_generation}.

\section{Conclusion}
\label{sec:conclusion}

We presented \textbf{Lightweight Aligned Residual Variational Autoencoders}, a framework for isolating interpretable latent factors in frozen language models. By anchoring variational posteriors to target reference distributions while reading from the adapter residual $\Delta h = h_{\text{LoRA}} - h_{\text{base}}$ rather than the adapted hidden state $h_{\text{LoRA}}$, our approach isolates chosen attributes and strips away base-model nuisance features such as surface language. Across zero-shot cross-lingual topic transfer and cross-lingual generation, adapter residuals produce modular representations that steer a frozen LLM without retraining, offering a general recipe for parameter-efficient factorization and control.

\section*{Limitations}

Our experiments are conducted on a single $0.5\text{B}$-parameter backbone (\texttt{Qwen2.5-0.5B}); while the residual mechanism is architecture-agnostic, verifying how $\Delta h$ scales to larger language models and encoder--decoder architectures remains future work. Finally, our evaluations rely on machine-translated test sets and an automated LDA judge of back-translated generations; complementing these metrics with human evaluation of fluency and stylistic nuance would provide a fuller picture of generation quality.

\section*{Ethics Statement}
This work uses a publicly available benchmark text dataset (20~Newsgroups) and open-weights pretrained language models (\texttt{Qwen2.5-0.5B}). No private user data, personally identifiable information, or human subjects were involved in training or evaluation. While controllable text generation can in principle be misused, our study focuses strictly on benign topical steering on standard academic benchmarks to investigate representation disentanglement.

\bibliographystyle{acl_natbib}
\bibliography{references}

\clearpage
\appendix
\section{Implementation and Training Details}
\label{app:implementation}

\paragraph{Architecture and Hyperparameters.}
Code and configurations for all experiments are available at {\small\url{https://github.com/LevonnPapikyan/adapter-residual-vae}}. Both encoder and decoder LoRA adapters use rank $r=16$, scaling factor $\alpha=32$, and zero dropout on all attention projections (query, key, value, and output) across every transformer block. The latent bottleneck dimension is $K=20$ for topic alignment. The encoder adapter, decoder adapter, and linear projections are trained jointly. All models are optimized using AdamW with learning rates $5\times 10^{-5}$ (encoder adapters), $2\times 10^{-4}$ (decoder adapter), and $10^{-3}$ (linear projections), batch size $16$, gradient norm clipping at $2.0$, and a linear warm-up over the first $5\%$ of steps followed by cosine decay to zero over $4$ epochs (selecting the checkpoint with the lowest loss on the $10\%$ held-out validation split). The encoder reads up to $512$ tokens and the decoder rewrites the first $128$ tokens.

\paragraph{Dataset and Evaluation.}
From the 20~Newsgroups training split we strip headers, footers, quoted replies, e-mail addresses, and PGP blocks, drop posts of $50$ characters or fewer and training posts that repeat a test post ($90\%$ or more of their 8-word shingles inside one test post), and keep posts with at least $5$ words in the LDA vocabulary, leaving $9{,}770$ documents ($8{,}793$ for training, $977$ for validation). The reference LDA model ($K=20$ topics) is fit on these documents with scikit-learn's batch variational Bayes ($100$ passes, default priors) over the OCTIS 20NewsGroup preprocessing and vocabulary ($1{,}612$ words). Multilingual test versions in German, French, Spanish, and Chinese are translated sentence-by-sentence with greedy decoding from the first $150$ words of each document using \texttt{\small Helsinki-NLP/opus-mt-en-\{de,fr,es,zh\}}. Linear probes are $\ell_2$-regularized logistic regression classifiers evaluated via 5-fold cross-validation across the 5,000 multilingual test instances ($1,000\text{ documents} \times 5\text{ languages}$), grouped by source document so that all five translations of a given document fall into the same fold.

\begin{figure*}[t]
    \centering
    \begin{subfigure}{\textwidth}
        \centering
        \includegraphics[width=\columnwidth]{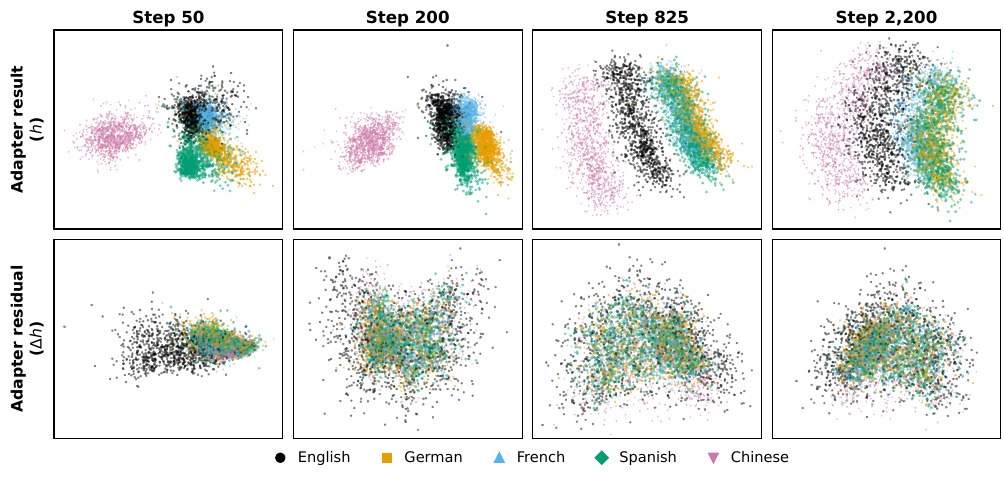}
        \caption{\footnotesize Colored by document language.}
        \label{fig:traj_lang}
    \end{subfigure}
    
    \vspace{0.6em}
    
    \begin{subfigure}{\textwidth}
        \centering
        \includegraphics[width=\columnwidth]{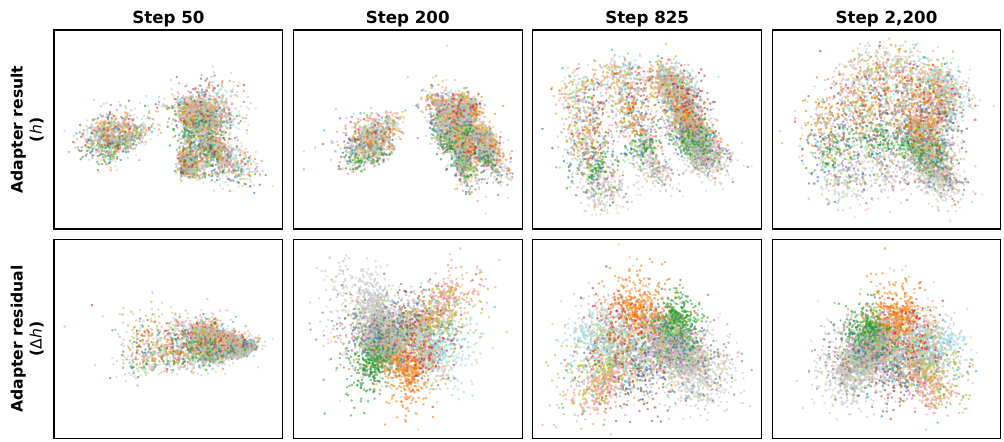}
        \caption{\footnotesize Colored by the reference LDA topic of the English source document.}
        \label{fig:traj_topic}
    \end{subfigure}
    \caption{\small PCA projections of the latent mean $\mu$ across 1,000 test documents in 5 languages at four training checkpoints (Steps 50, 200, 825, and 2,200; seed~0). In both panels, reading from  the adapter result $h_{\text{LoRA}}$ (\textbf{top row}) keeps languages separated and fragments topics by language, whereas reading from the adapter residual $\Delta h$ (\textbf{bottom row}) merges all five languages early in training so cross-lingual semantic topic clusters emerge.}
    \label{fig:traj_combined}
\end{figure*}

\begin{table*}[t!]
\centering
\small
\resizebox{\textwidth}{!}{%
\begin{tabular}{lccccc c}
\toprule
 & \multicolumn{5}{c}{\textbf{Topic Accuracy} ($\uparrow$)} & \textbf{Language Acc.} ($\downarrow$) \\
\cmidrule(lr){2-6}
\textbf{Method} & \textbf{English} & \textbf{German} & \textbf{French} & \textbf{Spanish} & \textbf{Chinese} & \textbf{All 5 Langs} \\
\midrule
Majority topic baseline & 0.126 & 0.126 & 0.126 & 0.126 & 0.126 & -- \\
LDA on translated text & 1.000 & 0.232 & 0.338 & 0.250 & 0.098 & -- \\
Frozen Qwen + linear map & 0.510 & 0.205 & 0.220 & 0.204 & 0.291 & 0.80 \\
\midrule
Adapter result ($\mu$ from $h_{\text{LoRA}}$) & \cellcolor{green!18}0.681 $\pm$ 0.009 & 0.440 $\pm$ 0.040 & 0.526 $\pm$ 0.024 & 0.467 $\pm$ 0.055 & 0.559 $\pm$ 0.026 & \cellcolor{red!18}0.72 $\pm$ 0.03 \\
Adapter residual ($\mu$ from $\Delta h$) & 0.638 $\pm$ 0.012 & \cellcolor{green!18}0.543 $\pm$ 0.007 & \cellcolor{green!18}0.565 $\pm$ 0.014 & \cellcolor{green!18}0.577 $\pm$ 0.016 & \cellcolor{green!18}0.578 $\pm$ 0.013 & 0.37 $\pm$ 0.03 \\
\midrule
Seeds $\Delta h$ beats $h_{\text{LoRA}}$ & \cellcolor{red!18}0 / 5 & \cellcolor{green!18}5 / 5 & \cellcolor{green!18}5 / 5 & \cellcolor{green!18}5 / 5 & \cellcolor{yellow!18}3 / 5 & \cellcolor{green!18}5 / 5 \\
\bottomrule
\end{tabular}%
}
\caption{\small Zero-shot cross-lingual topic accuracy and language predictability for models trained solely on English text (Section~\ref{sec:exp1-protocol}, 1,000 test documents, mean $\pm$ std across 5 seeds). \textbf{Topic Accuracy:} proportion of test documents whose top predicted topic ($\arg\max \mu$) matches the reference English LDA top topic (higher is better). \textbf{Language Acc.:} 5-fold cross-validated linear probe accuracy predicting document language from $\text{softmax}(\mu)$ (chance $= 0.20$, lower is better).}
\label{tab:cross_lingual_details}
\end{table*}

\section{Additional Cross-Lingual Transfer Results}
\label{app:cross_lingual}

\paragraph{Latent Space Training Dynamics.}
Figures~\ref{fig:traj_lang} and~\ref{fig:traj_topic} extend the final-checkpoint visualization in Figure~\ref{fig:tsne_single} by tracking the PCA projection of the posterior mean $\mu$ across four training checkpoints (Steps 50 to 2,200) for seed~0 on the 1,000 multilingual test documents. When reading from the full adapter hidden state $h_{\text{LoRA}}$ (top rows), documents remain sharply partitioned into five distinct language clusters throughout training (Figure~\ref{fig:traj_lang}), with semantic topics sub-clustered inside each language island rather than aligned across languages (Figure~\ref{fig:traj_topic}). In contrast, reading from the adapter residual $\Delta h = h_{\text{LoRA}} - h_{\text{base}}$ (bottom rows) strips away the linguistic separation that is present in the very first checkpoint: language clusters rapidly dissolve into a single overlapping manifold (Figure~\ref{fig:traj_lang}), allowing semantic topic clusters to emerge cleanly across all five languages simultaneously as alignment progresses (Figure~\ref{fig:traj_topic}).

\paragraph{Granular Zero-Shot Transfer Breakdown.}
Table~\ref{tab:cross_lingual_details} reports exact topic accuracy and language predictability across all five random seeds for the models trained exclusively on English text (Section~\ref{sec:exp1-protocol}). While reading from $h_{\text{LoRA}}$ achieves higher in-domain English topic accuracy ($0.681$ vs.\ $0.638$), it retains strong surface language leakage ($0.72 \pm 0.03$ language probe accuracy) and suffers substantial degradation on unseen languages. Subtracting the base representation via $\Delta h$ cuts language predictability nearly in half to $0.37 \pm 0.03$ across all $5/5$ seeds and improves mean zero-shot topic accuracy in every non-English language—outperforming $h_{\text{LoRA}}$ in $5/5$ seeds on German ($0.543$ vs.\ $0.440$), French ($0.565$ vs.\ $0.526$), and Spanish ($0.577$ vs.\ $0.467$), and in $3/5$ seeds on Chinese ($0.578$ vs.\ $0.559$). Notably, $\Delta h$ also substantially reduces cross-seed variance on non-English inputs (e.g., lowering standard deviation from $0.040$ to $0.007$ on German and $0.055$ to $0.016$ on Spanish).

\end{document}